\documentclass[10pt,logo]{nvidiatechreport}
\usepackage[utf8]{inputenc}
\usepackage[T1]{fontenc}
\usepackage{times}
\usepackage[numbers,sort&compress]{natbib}
\usepackage{multirow,pgfplots}
\usepackage[section]{placeins} %
\pgfplotsset{compat=1.17}
\usetikzlibrary{arrows.meta} %
\usepackage{xspace}

\renewcommand{\today}{2026-12-31}
\hypersetup{urlcolor=nvidiagreen}
\makeatletter
\renewcommand{\maketitle}{\thispagestyle{firststyle}\begingroup
{\raggedright\color{nvidiagreen}\bfseries\fontsize{17}{20}\selectfont\@title\par}\vspace{6pt}
\centering
{\bfseries\fontsize{9}{16}\selectfont\people\par}
{\fontsize{8.7}{11}\selectfont\places\par}
{\fontsize{8.2}{10}\selectfont\roles\par}\endgroup\vspace{16pt}}
\newcommand{\firstabstract}[1]{{\linespread{1.1}\fontsize{10}{12}\selectfont #1\par}\vspace{4pt}}
\makeatother

\makeatletter\newcommand{\asfigure}{\def\@captype{figure}}\makeatother
\newsavebox{\tabbox}
\newcommand{\fittab}[1]{\sbox{\tabbox}{\input{tab/paper/#1}\unskip}\ifdim\wd\tabbox>\linewidth\resizebox{\linewidth}{!}{\usebox{\tabbox}}\else\usebox{\tabbox}\fi}

\title{The Weight of Intelligence: How~Many~Experts~Does~a~Robot~Need?}
\newcommand{\people}{Zaijia Yang\quad Chuanrui Zhang\textsuperscript{\normalfont$\dagger$}\quad Dikai Liu\quad Lu Shi\quad Ruihua Zhang\quad Duomin Wang\textsuperscript{\normalfont$\ddagger$}\quad Ziwei Wang\textsuperscript{\normalfont$\ddagger$}}
\newcommand{\places}{NVIDIA\qquad Nanyang Technological University}
\newcommand{\linkicon}[1]{\raisebox{-0.15em}{\begin{tikzpicture}[x=.0556em,y=-.0556em,line width=.075em,line cap=round,line join=round,nvidiagreen]
\useasboundingbox (0,0) rectangle (18,18);#1\end{tikzpicture}}\hspace{0.35em}}
\newcommand{\pageicon}{\linkicon{\draw (10.5,1.5) -- (3.75,1.5) .. controls (3.336,1.5) and (3,1.836) .. (3,2.25) -- (3,15.75) .. controls (3,16.164) and (3.336,16.5) .. (3.75,16.5) -- (14.25,16.5) .. controls (14.664,16.5) and (15,16.164) .. (15,15.75) -- (15,6) -- cycle (10.5,1.5) -- (10.5,6) -- (15,6) (6,9) -- (12,9) (6,12) -- (12,12) (6,6) -- (7.5,6);}}
\newcommand{\codeicon}{\linkicon{\draw (12,13.5) -- (16.5,9) -- (12,4.5) (6,4.5) -- (1.5,9) -- (6,13.5);}}
\newcommand{\links}{{\fontsize{9}{11}\selectfont\href{https://nvlabs.github.io/USDCraft/woi-rua/}{\pageicon\textbf{Project Page}}\hspace{1.5em}\href{https://github.com/NVlabs/USDCraft/tree/woi-rua}{\codeicon\textbf{Code}}}}
\newcommand{\roles}{\textsuperscript{$\dagger$}Project lead\qquad \textsuperscript{$\ddagger$}Corresponding author\par\vspace{4pt}\links}

\begin{document}
\maketitle
\firstabstract{Large language models (LLMs) are a promising path to general robots: as robot-use agents (RUAs), they take on new tasks without any robot-specific training. The capable ones, however, are very large.
DeepSeek V4.1 Flash 1214 has 763 billion parameters, and even its 1-bit version needs 140\,GB of GPU memory, too much for a workstation GPU.
We argue that this size is needed for training, not for deployment: once a large model is trained well, a single task such as operating a robot uses only a part of it, and the rest can be deleted.
We test this on Mixture-of-Experts (MoE) models. We record which experts a model selects while it controls a robot, and delete the rarely selected ones without any retraining. We call the pruned model \emph{WoI-RUA}: the Weight of Intelligence (WoI) model for robot-use agents.
Without two thirds of its experts, DeepSeek operates the robot almost as well as before: its success rate over 500 simulated episodes goes from 57.6\% to 56.0\%.
It now needs only 51\,GB of GPU memory.
Across six open models and more than 10,000 simulated episodes, at least half of the experts can be deleted.
The pruned DeepSeek also works in another simulator and on a real robot.
Finally, the pruned 1-bit DeepSeek runs on a single 32\,GB RTX 5090 at 60 tokens per second, which brings large models within reach as local robot-use agents.}

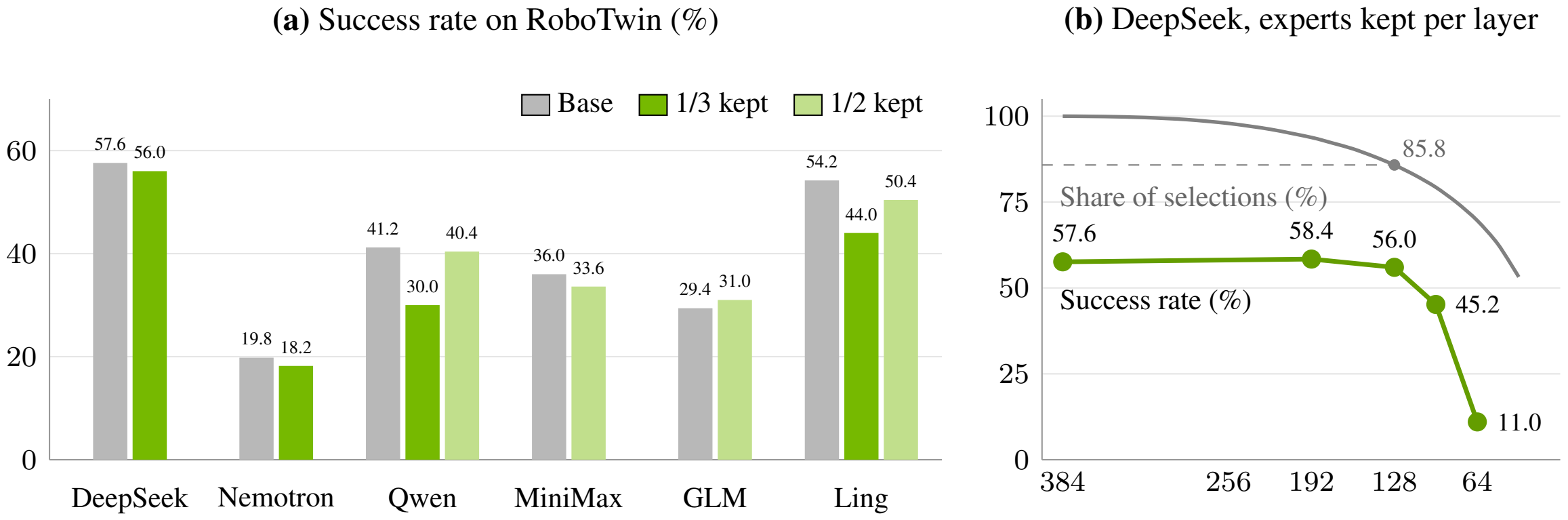
\begin{figure}[!h]
\centering
\begin{tikzpicture}
\begin{axis}[name=models, ybar, bar shift=0pt, bar width=9.5pt, width=.62\linewidth, height=5.1cm, xmin=.45, xmax=6.55, ymin=0, ymax=70, xtick={1,...,6}, xticklabels={DeepSeek,Nemotron,Qwen,MiniMax,GLM,Ling}, ytick={0,20,40,60}, axis lines*=left, ymajorgrids, grid style={black!10}, tick style={draw=none}, axis line style={black!40}, tick label style={font=\footnotesize}, title={\textbf{(a)} Success rate on RoboTwin (\%)}, title style={font=\small, yshift=8pt}, nodes near coords={\pgfmathprintnumber[assume math mode=true]{\pgfplotspointmeta}}, nodes near coords style={font=\tiny, /pgf/number format/.cd, fixed, fixed zerofill, precision=1}, legend style={at={(1,1.06)}, anchor=north east, draw=none, fill=none, legend columns=3, font=\footnotesize, /tikz/every even column/.append style={column sep=5pt}}, legend image post style={xscale=.45}]
\addplot[fill=black!28, draw=none, area legend] coordinates {(0.865,57.6) (1.865,19.8) (2.730,41.2) (3.865,36.0) (4.865,29.4) (5.730,54.2)}; \addlegendentry{Base}
\addplot[fill=nvidiagreen, draw=none, area legend] coordinates {(1.135,56.0) (2.135,18.2) (3.000,30.0) (6.000,44.0)}; \addlegendentry{1/3 kept}
\addplot[fill=nvidiagreen!45, draw=none, area legend] coordinates {(3.270,40.4) (4.135,33.6) (5.135,31.0) (6.270,50.4)}; \addlegendentry{1/2 kept}
\end{axis}
\begin{axis}[at={(models.right of south east)}, anchor=left of south west, xshift=8pt, width=.40\linewidth, height=5.1cm, x dir=reverse, xmin=0, xmax=400, ymin=0, ymax=105, xtick={384,256,192,128,64}, ytick={0,25,50,75,100}, axis lines*=left, ymajorgrids, grid style={black!10}, tick style={draw=none}, axis line style={black!40}, tick label style={font=\footnotesize}, title={\textbf{(b)} DeepSeek, experts kept per layer}, title style={font=\small, yshift=8pt}, clip=false]
\addplot[black!50, line width=1pt, smooth] coordinates {(384,100.0) (352,99.9) (320,99.6) (288,99.0) (256,97.9) (224,96.2) (192,93.8) (176,92.2) (160,90.5) (144,88.3) (128,85.8) (112,82.8) (96,79.3) (80,74.9) (64,69.6) (48,62.7) (32,53.2)};
\draw[black!50, dashed] (axis cs:400,85.8) -- (axis cs:128,85.8);
\fill[black!50] (axis cs:128,85.8) circle (1.6pt);
\node[font=\scriptsize, text=black!60, anchor=south west, inner sep=2pt] at (axis cs:128,85.8) {85.8};
\addplot[nvidiagreen!85!black, line width=1.3pt, mark=*, mark size=2pt] coordinates {(384,57.6) (192,58.4) (128,56.0) (96,45.2) (64,11.0)};
\node[font=\footnotesize, text=black!60, anchor=west] at (axis cs:396,76) {Share of selections (\%)};
\node[font=\footnotesize, anchor=west] at (axis cs:396,46) {Success rate (\%)};
\node[font=\scriptsize, anchor=south, yshift=2pt] at (axis cs:375,57.6) {57.6};
\node[font=\scriptsize, anchor=south, yshift=2pt] at (axis cs:192,58.4) {58.4};
\node[font=\scriptsize, anchor=south, yshift=2pt] at (axis cs:128,56.0) {56.0};
\node[font=\scriptsize, anchor=west, xshift=2pt] at (axis cs:96,45.2) {45.2};
\node[font=\scriptsize, anchor=west, xshift=2pt] at (axis cs:64,11.0) {11.0};
\end{axis}
\end{tikzpicture}
\caption{\textbf{Does a robot need every expert?}
(a) Six models before and after pruning. (b) DeepSeek with only its most used experts kept: its success rate (green), and the share of all selections that these experts receive in the base model (gray).}
\label{fig:teaser}
\end{figure}

\section{Introduction}
\label{sec:intro}
A growing number of works operate robots directly with large language models (LLMs), whose strong generalization lets them take on new tasks without any robot-specific training~\cite{liang2022cap,chu2026openrua,gao2026hexashell,wang2026auriga}. Unlike policies trained on robot demonstrations~\cite{kim2024openvla}, such robot-use agents (RUAs)~\cite{isola2026rua} use the robot as a tool through a harness, with which they observe the scene, act by calling functions or writing code, and respond to the result. However, LLMs that can operate a robot without further training are usually very large~\cite{fan2026captain}, because a general-purpose LLM is trained to cover a very broad range of knowledge and skills. Many of the largest LLMs are built on the Mixture-of-Experts (MoE) architecture~\cite{shazeer2017moe,deepseek2024v3}, in which each layer contains many experts but activates only a few of them for every token. This keeps the computation low but does not reduce the memory, since any token may select any expert and all of them must therefore remain loaded. For example, DeepSeek V4.1 Flash 1214 activates only 6 of its 384 experts per layer for each token, yet even its 1-bit version occupies 140\,GB of GPU memory, which makes it hard to deploy locally.

While this size may be needed to train a capable model, it is not necessarily needed to deploy one, because operating a robot is much narrower than everything that an LLM is trained for. We therefore ask whether a robot still needs every expert once a large model is trained well. For language tasks such as mathematics and coding, prior work has shown that a few examples suffice to identify the experts a domain relies on, and that removing the others causes little loss~\cite{dong2025easyep,lasby2025reap}. It is unclear whether this also holds for robots, where the model has to understand images, reason about a 3D scene and write code in a closed loop. If it does, the experts that a robot rarely uses could be deleted, which would greatly reduce the memory footprint and make local deployment possible.

To answer this question, we let LLMs operate a robot through a harness that contains no solution for any task and is the same for all models. In every turn, the model reasons about the scene and writes code that calls perception and motion functions, and the harness runs this code and returns the results and images. Each base model first attempts the 50 tasks of RoboTwin~2.0~\cite{chen2025robotwin}, while we record which experts every layer selects as the model reads its input, thinks and writes code. We then rank the experts of each layer by how often they are selected and delete those at the bottom without any retraining. The pruned model, which we call \emph{WoI-RUA}, operates the robot through the same harness, so that the two versions of a model differ only in their experts. To test whether the result holds beyond the episodes used for the selection, we evaluate the pruned models in new scenes and on another benchmark, LIBERO-Pro~\cite{zhou2025liberopro}, and run DeepSeek on a real robot arm, with the experts still selected on RoboTwin. Finally, we deploy the pruned DeepSeek on a single GPU. If the GPU cannot hold all remaining experts, the same ranking decides which of them start in GPU memory, and the others are copied from RAM when they are selected. In total, we evaluate six open models from six developers in more than 10,000 simulated episodes. The results suggest training a large model and deploying only the part of it that the task needs. Our main findings are as follows.

\begin{itemize}
\item \textbf{A third of the experts is enough for DeepSeek, fewer is not.} The most used third, 128 of 384 experts per layer, receives 85.8\% of all selections. With only this third, success goes from 57.6\% to 56.0\% over 500 episodes. With fewer, it falls quickly, to 11.0\% with 64 experts (Section~\ref{sec:exp:main}).
\item \textbf{The result holds across six open models and transfers to another benchmark.} In all six models, half or more of the experts can be deleted. DeepSeek and Nemotron need only a third of them, and the other four models need about half. The experts selected on RoboTwin also work on LIBERO-Pro, where five of the six models stay within 3 points of their base model and Ling loses 6 (Section~\ref{sec:exp:main}).
\item \textbf{A few dozen episodes are enough to select the experts.} When we select the experts on only 50 or 25 RoboTwin episodes instead of 150, almost all of them stay the same, and the robot succeeds as often. Selecting them on LIBERO-Pro works as well (Section~\ref{sec:exp:choice}).
\item \textbf{The smaller model runs on one GPU, and faster.} On a 96\,GB RTX PRO 6000, all remaining experts of DeepSeek fit on the GPU, and the writing speed rises from 60 to 87 tokens per second. On a 32\,GB RTX 5090, not all of them fit, but the pruned model still writes 60 tokens per second, as many as the base model on the larger GPU (Section~\ref{sec:exp:speed}).
\item \textbf{It also works on a real robot, and overthinks less often.} With the experts selected on RoboTwin, the pruned DeepSeek succeeds in 20 of 30 episodes on a real robot arm, as many as the base model. The base model overthinks more often and writes more than 100,000 tokens in 69 of 500 RoboTwin episodes, against 33 for the pruned model (Section~\ref{sec:exp:real}).
\end{itemize}

\section{Method}
\label{sec:method}
\begin{figure}[!htbp]
\centering
\begin{tikzpicture}[x=1cm,y=1cm,font=\footnotesize,
 box/.style={draw=black!35,rounded corners=2pt,fill=black!3,minimum width=3.35cm,minimum height=2.75cm},
 head/.style={font=\footnotesize\bfseries,anchor=north},
 note/.style={font=\scriptsize,align=center,anchor=south,text=black!75},
 go/.style={-{Stealth[length=5pt]},black!60,line width=.8pt}]
\foreach \i/\t/\n in {0/{1. Operate and record}/{the base model writes code;\\we record its experts},1/{2. Rank}/{by how often each expert\\is selected, per layer},2/{3. Delete}/{keep the top $K$ of $E$\\experts in every layer},3/{4. Run locally}/{same harness,\\one GPU\vphantom{p}}}{
 \node[box] (b\i) at (4.05*\i,0) {};
 \node[head] at ([yshift=-4pt]b\i.north) {\t};
 \node[note] at ([yshift=3pt]b\i.south) {\n};}
\foreach \i/\j in {0/1,1/2,2/3}\draw[go] ([xshift=1pt]b\i.east)--([xshift=-1pt]b\j.west);
\node[draw=black!45,rounded corners=1.5pt,fill=white,minimum width=1cm,minimum height=.55cm] (m) at (-.95,.12) {LLM};
\node[draw=black!45,rounded corners=1.5pt,fill=white,minimum width=1cm,minimum height=.55cm] (r) at (.95,.12) {Robot};
\draw[go] (m.north east) to[bend left=25] node[above,font=\tiny,inner sep=1pt]{code} (r.north west);
\draw[go] (r.south west) to[bend left=25] node[below,font=\tiny,inner sep=1pt]{results, images} (m.south east);
 \fill[nvidiagreen] (2.97,-.3) rectangle ++(.18,0.95);
 \fill[nvidiagreen] (3.21,-.3) rectangle ++(.18,0.78);
 \fill[nvidiagreen] (3.45,-.3) rectangle ++(.18,0.6);
 \fill[black!25] (3.69,-.3) rectangle ++(.18,0.42);
 \fill[black!25] (3.93,-.3) rectangle ++(.18,0.24);
 \fill[black!25] (4.17,-.3) rectangle ++(.18,0.16);
 \fill[black!25] (4.41,-.3) rectangle ++(.18,0.1);
 \fill[black!25] (4.65,-.3) rectangle ++(.18,0.06);
 \fill[black!25] (4.89,-.3) rectangle ++(.18,0.04);
 \draw[fill=nvidiagreen,draw=nvidiagreen] (7.02,-0.25) rectangle ++(.18,.22);
 \draw[fill=white,draw=black!35,densely dotted] (7.26,-0.25) rectangle ++(.18,.22);
 \draw[fill=white,draw=black!35,densely dotted] (7.50,-0.25) rectangle ++(.18,.22);
 \draw[fill=white,draw=black!35,densely dotted] (7.74,-0.25) rectangle ++(.18,.22);
 \draw[fill=white,draw=black!35,densely dotted] (7.98,-0.25) rectangle ++(.18,.22);
 \draw[fill=nvidiagreen,draw=nvidiagreen] (8.22,-0.25) rectangle ++(.18,.22);
 \draw[fill=white,draw=black!35,densely dotted] (8.46,-0.25) rectangle ++(.18,.22);
 \draw[fill=nvidiagreen,draw=nvidiagreen] (8.70,-0.25) rectangle ++(.18,.22);
 \draw[fill=white,draw=black!35,densely dotted] (8.94,-0.25) rectangle ++(.18,.22);
 \draw[fill=white,draw=black!35,densely dotted] (7.02,0.07) rectangle ++(.18,.22);
 \draw[fill=nvidiagreen,draw=nvidiagreen] (7.26,0.07) rectangle ++(.18,.22);
 \draw[fill=white,draw=black!35,densely dotted] (7.50,0.07) rectangle ++(.18,.22);
 \draw[fill=white,draw=black!35,densely dotted] (7.74,0.07) rectangle ++(.18,.22);
 \draw[fill=white,draw=black!35,densely dotted] (7.98,0.07) rectangle ++(.18,.22);
 \draw[fill=white,draw=black!35,densely dotted] (8.22,0.07) rectangle ++(.18,.22);
 \draw[fill=nvidiagreen,draw=nvidiagreen] (8.46,0.07) rectangle ++(.18,.22);
 \draw[fill=white,draw=black!35,densely dotted] (8.70,0.07) rectangle ++(.18,.22);
 \draw[fill=nvidiagreen,draw=nvidiagreen] (8.94,0.07) rectangle ++(.18,.22);
 \draw[fill=nvidiagreen,draw=nvidiagreen] (7.02,0.39) rectangle ++(.18,.22);
 \draw[fill=white,draw=black!35,densely dotted] (7.26,0.39) rectangle ++(.18,.22);
 \draw[fill=nvidiagreen,draw=nvidiagreen] (7.50,0.39) rectangle ++(.18,.22);
 \draw[fill=white,draw=black!35,densely dotted] (7.74,0.39) rectangle ++(.18,.22);
 \draw[fill=white,draw=black!35,densely dotted] (7.98,0.39) rectangle ++(.18,.22);
 \draw[fill=white,draw=black!35,densely dotted] (8.22,0.39) rectangle ++(.18,.22);
 \draw[fill=white,draw=black!35,densely dotted] (8.46,0.39) rectangle ++(.18,.22);
 \draw[fill=nvidiagreen,draw=nvidiagreen] (8.70,0.39) rectangle ++(.18,.22);
 \draw[fill=white,draw=black!35,densely dotted] (8.94,0.39) rectangle ++(.18,.22);
\node[draw=black!45,rounded corners=1.5pt,fill=white,minimum width=1.05cm,minimum height=.55cm] (p) at (12.15-.9,.12) {Pruned};
\node[draw=black!45,rounded corners=1.5pt,fill=white,minimum width=1cm,minimum height=.55cm] (s) at (12.15+.95,.12) {Robot};
\draw[go] (p.north east) to[bend left=25] (s.north west);
\draw[go] (s.south west) to[bend left=25] (p.south east);
\end{tikzpicture}
\caption{\textbf{From the base model to one that runs locally.} The base model operates the robot by writing code. We record the experts it selects, rank them within each layer, and delete the ones at the bottom. The pruned model then operates the robot through the same harness.}
\label{fig:pipeline}
\end{figure}
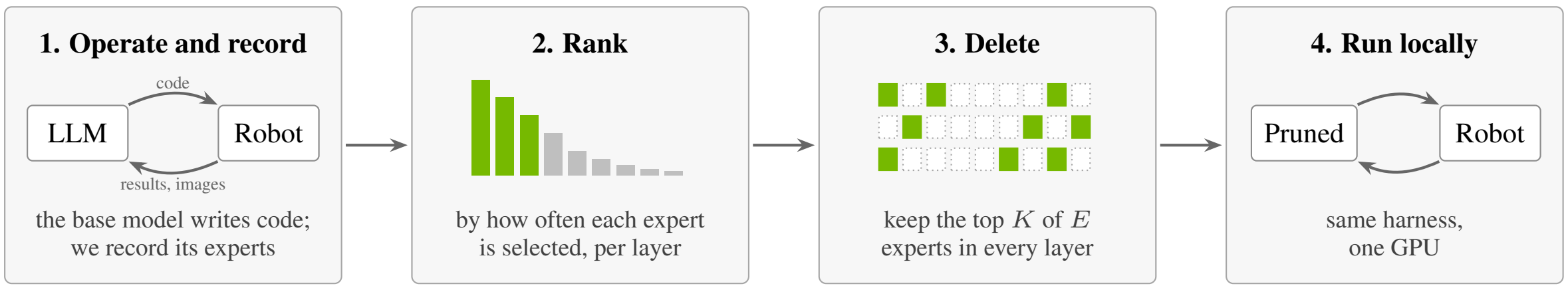
We turn a base model that operates a robot into a smaller one that does the same on a single GPU, as shown in Figure~\ref{fig:pipeline}. The base model first operates the robot through a harness, while we record which experts it selects. This record gives a ranking of the experts in every layer, and the experts at the bottom are deleted without any retraining. If the remaining experts still do not fit on the GPU, the same ranking decides which of them are placed there. We describe the harness in Section~\ref{sec:method:rua}, the recording in Section~\ref{sec:method:record}, the ranking and deletion in Section~\ref{sec:method:rank}, and the deployment in Section~\ref{sec:method:deploy}.

\subsection{Robot-use harness}
\label{sec:method:rua}
An LLM reads text and images and writes text, so it cannot move a robot by itself. We therefore build a light RUA harness based on PyRUA-Lean~\cite{si2026fewer}, which runs the code that the model writes and returns what happened, and use it for recording as well as for testing. An episode in this harness is a loop between the model and the robot. At the start, the model receives the instruction, a description of the robot and its budget. In every turn, it reasons about the scene and writes Python code. The harness runs this code and returns the printed results, any error message and the images that the code asked for. Based on this feedback, the model decides on the next step, until it declares the task finished or the budget is used up.

The code controls the robot through a small set of functions. Perception functions find an object by name and compute its 3D position from depth and camera calibration. Motion functions move an arm to a target pose or set a gripper, and report whether the target was reached. A single piece of code can therefore locate a block, move above it, grasp it, and check the gripper opening before lifting it.

We change PyRUA-Lean in how the model acts, what it is told and how its code runs. The model now reasons before it acts, and its calls and their results are kept in the history as native tool messages instead of tagged text. The prompt states all limits of an episode, and every result reports how many replies are left, so that the model can plan its remaining steps. For 15 tasks, PyRUA-Lean also tells the model when the task counts as complete. We replace these lines with one generic line for all tasks, so that the harness gives no task-specific help. Finally, the code runs in an isolated process that is restarted after a fault, and a reply that is cut off at the token limit is never executed.

\subsection{Recording expert usage}
\label{sec:method:record}
Because the router of an MoE layer chooses experts anew for every token, we can only find out which of them a robot needs while the model is running. We therefore start from the base model, which still has all its experts, and let it attempt the 50 tasks of RoboTwin~2.0 in three scenes each, 150 episodes in total. Meanwhile, we record which experts are selected in every layer for every token. Successful and failed episodes are both used, so the selection does not depend on the outcome.

Within an episode, the model reads the instruction, the results and the images, reasons about the next step, and writes the code that moves the robot. Since these three phases may rely on different experts, we keep their tokens apart and call them \emph{prefill}, \emph{thinking} and \emph{answer}.

\subsection{Ranking and deleting experts}
\label{sec:method:rank}
The records show that some experts are used far more than others. In DeepSeek, the most used third receives 85.8\% of the selections (Figure~\ref{fig:teaser}b), which suggests that the robot may not need the rest. Formally, consider a model with $L$ MoE layers and $E$ experts per layer. For every token, the router of each layer selects $k$ of the $E$ experts, with $k \ll E$. In each layer $\ell$, we look for a set $\mathcal{S}_\ell$ of $K<E$ experts with which the model can still operate the robot. To find it, we rank the experts of each layer by how often they are selected, a criterion that Liu et al.~\cite{liu2026score} find useful when the target is one specific task, as it is here.

However, simply counting all selections would favor the phase with the most tokens. In the 150 episodes of DeepSeek, thinking accounts for 59\% of the tokens, but the code that moves the robot for only 7\%. We therefore give the three phases equal weight, so that an expert used mainly for writing code can still rank high. Let $f_p(\ell,e)$ be the fraction of tokens in phase $p$ for which layer $\ell$ selects expert $e$, averaged over the tasks. The score of an expert is
\begin{equation}
s(\ell,e)=\tfrac{1}{3}\left(f_{\mathrm{prefill}}(\ell,e)+f_{\mathrm{think}}(\ell,e)+f_{\mathrm{answer}}(\ell,e)\right).
\label{eq:score}
\end{equation}

The set $\mathcal{S}_\ell$ consists of the $K$ experts with the highest scores in layer $\ell$, and all others are removed from the weights. For DeepSeek, we keep the top third, 128 of 384 experts, and Section~\ref{sec:exp:main} tests how many the other models need. The router then selects its $k$ experts among those that are left, so the computation per token stays the same, while the memory shrinks. If one expert takes $m$ bytes and the rest of the model takes $M_0$, the weights take
\begin{equation}
M(K)=M_0+L\,K\,m.
\label{eq:memory}
\end{equation}
Since most of the weights are experts, the memory falls almost in proportion to $K$. For DeepSeek, it drops from 140 to 51\,GB.

\subsection{Local deployment}
\label{sec:method:deploy}
At this size, the pruned DeepSeek fits completely on a single 96\,GB workstation GPU. A consumer GPU such as the RTX 5090, however, has only 32\,GB, which holds about 60 of the 128 experts per layer next to the context. We therefore use the ranking a second time and place the highest-ranked experts of each layer in GPU memory at the start, while the others stay in RAM, an idea also used by Fiddler~\cite{kamahori2024fiddler}.

If this placement stayed fixed, 58 of the 240 selections per token would fall on experts in RAM. We therefore let it adapt while the model writes. When the model selects an expert that is only in RAM, the expert is copied to the GPU and replaces one that has been used little recently. As a result, only 22 of the 240 selections per token need a copy, and the others are served directly from GPU memory. Section~\ref{sec:exp:speed} reports the resulting speed.

\section{Experiments}
\label{sec:experiments}
We first describe the setup and compare six models before and after pruning on RoboTwin, in new scenes and on LIBERO-Pro (Section~\ref{sec:exp:main}). We then vary the episodes from which the experts are selected (Section~\ref{sec:exp:choice}), measure the speed of the pruned DeepSeek on a single GPU (Section~\ref{sec:exp:speed}), and run it on a real robot (Section~\ref{sec:exp:real}).

\subsection{Setup}
\label{sec:exp:setup}
We test the models in two simulators. RoboTwin~2.0~\cite{chen2025robotwin} has 50 two-arm tasks, and one seed gives one initial scene for each task, that is, 50 episodes. LIBERO-Pro~\cite{zhou2025liberopro} changes the object positions, goals, object appearance, wording or environment of the LIBERO tasks, and we use the 80 tasks with changed positions or changed goals. In both simulators, an episode is a success if the official check of the task passes at any step within the budget, as in the official evaluation.

The experts of each model are selected once, on RoboTwin seeds 1--3 (Section~\ref{sec:method}), and the same pruned model is used in all tests except those of Section~\ref{sec:exp:choice}, which compares selections. On RoboTwin, we run seeds 1--10, which gives 500 episodes per model, and seeds 4--10 are not used for the selection. On LIBERO-Pro, we run five episodes of each task, 400 per model. The base and the pruned version of a model run the same tasks and seeds with the same harness and budget. DeepSeek runs locally in a 1-bit version. Model sizes count the weights on the GPU, while the memory tables of DeepSeek and Qwen stay in RAM. Table~\ref{tab:versions} and Appendix~\ref{sec:app:setup} list the model versions and the other settings.

\subsection{Before and after pruning}
\label{sec:exp:main}
\begin{table}[!htbp]
\centering\footnotesize
\setlength{\tabcolsep}{4pt}
\caption{\textbf{The six models before and after pruning.}
Experts are given per layer, with the GB of weights on the GPU in brackets. The green numbers are the change in percentage points. With 1/3 kept, MiniMax and GLM were stopped after 51 and 141 RoboTwin episodes, and their base covers the same episodes.}
\label{tab:main}
\begin{tabular}{@{}lrlcc*{2}{rrr}@{}}
\toprule
 & Params &  & Experts, base\,$\rightarrow$\,pruned &  & \multicolumn{3}{c}{RoboTwin} & \multicolumn{3}{c}{LIBERO-Pro} \\
\cmidrule(lr){6-8}\cmidrule(l){9-11}
Model & (B) & Version & (GPU memory, GB) & Kept & Base & \multicolumn{2}{c}{Pruned} & Base & \multicolumn{2}{c}{Pruned} \\
\midrule
DeepSeek V4.1 Flash 1214 & 763 & 1-bit UD-IQ1\_M & 384\,$\rightarrow$\,\makebox[1.6em][r]{128} \makebox[5.6em][l]{(140\,$\rightarrow$\,51)} & 1/3 & 57.6 & 56.0 & \textcolor{nvidiagreen}{\textbf{$-1.6$}} & 60.3 & 58.5 & \textcolor{nvidiagreen}{\textbf{$-1.8$}} \\
\addlinespace[3pt]
Nemotron 3.5 Super VL & 120 & 4-bit NVFP4 & 512\,$\rightarrow$\,\makebox[1.6em][r]{171} \makebox[5.6em][l]{(78\,$\rightarrow$\,34)} & 1/3 & 19.8 & 18.2 & \textcolor{nvidiagreen}{\textbf{$-1.6$}} & 9.0 & 6.3 & \textcolor{nvidiagreen}{\textbf{$-2.7$}} \\
\addlinespace[3pt]
\multirow{2}{*}{Qwen3.8-Flash-Next} & \multirow{2}{*}{180} & \multirow{2}{*}{8-bit Q8\_0} & 512\,$\rightarrow$\,\makebox[1.6em][r]{171} \makebox[5.6em][l]{(134\,$\rightarrow$\,48)} & 1/3 & \multirow{2}{*}{41.2} & 30.0 & \textcolor{nvidiagreen}{\textbf{$-11.2$}} & \multirow{2}{*}{27.0} & 21.3 & \textcolor{nvidiagreen}{\textbf{$-5.7$}} \\
 &  &  & 512\,$\rightarrow$\,\makebox[1.6em][r]{256} \makebox[5.6em][l]{(134\,$\rightarrow$\,70)} & 1/2 &  & 40.4 & \textcolor{nvidiagreen}{\textbf{$-0.8$}} &  & 29.0 & \textcolor{nvidiagreen}{\textbf{$+2.0$}} \\
\addlinespace[3pt]
\multirow{2}{*}{MiniMax M3.1 Flash} & \multirow{2}{*}{428} & \multirow{2}{*}{4-bit NVFP4} & 128\,$\rightarrow$\,\makebox[1.6em][r]{43} \makebox[5.6em][l]{(250\,$\rightarrow$\,96)} & 1/3 & 39.2 & 0.0 & \textcolor{nvidiagreen}{\textbf{$-39.2$}} & \multirow{2}{*}{20.3} & -- &  \\
 &  &  & 128\,$\rightarrow$\,\makebox[1.6em][r]{64} \makebox[5.6em][l]{(250\,$\rightarrow$\,134)} & 1/2 & 36.0 & 33.6 & \textcolor{nvidiagreen}{\textbf{$-2.4$}} &  & 19.0 & \textcolor{nvidiagreen}{\textbf{$-1.3$}} \\
\addlinespace[3pt]
\multirow{2}{*}{GLM-5.3-Flash} & \multirow{2}{*}{321} & \multirow{2}{*}{8-bit Q8\_0} & 288\,$\rightarrow$\,\makebox[1.6em][r]{96} \makebox[5.6em][l]{(341\,$\rightarrow$\,120)} & 1/3 & 31.9 & 9.2 & \textcolor{nvidiagreen}{\textbf{$-22.7$}} & \multirow{2}{*}{17.5} & -- &  \\
 &  &  & 288\,$\rightarrow$\,\makebox[1.6em][r]{144} \makebox[5.6em][l]{(341\,$\rightarrow$\,175)} & 1/2 & 29.4 & 31.0 & \textcolor{nvidiagreen}{\textbf{$+1.6$}} &  & 16.8 & \textcolor{nvidiagreen}{\textbf{$-0.7$}} \\
\addlinespace[3pt]
\multirow{2}{*}{Ling 3.3 Flash} & \multirow{2}{*}{564} & \multirow{2}{*}{8-bit FP8} & 512\,$\rightarrow$\,\makebox[1.6em][r]{168} \makebox[5.6em][l]{(567\,$\rightarrow$\,198)} & 1/3 & \multirow{2}{*}{54.2} & 44.0 & \textcolor{nvidiagreen}{\textbf{$-10.2$}} & \multirow{2}{*}{41.5} & 33.8 & \textcolor{nvidiagreen}{\textbf{$-7.7$}} \\
 &  &  & 512\,$\rightarrow$\,\makebox[1.6em][r]{256} \makebox[5.6em][l]{(567\,$\rightarrow$\,292)} & 1/2 &  & 50.4 & \textcolor{nvidiagreen}{\textbf{$-3.8$}} &  & 35.8 & \textcolor{nvidiagreen}{\textbf{$-5.7$}} \\
\bottomrule
\end{tabular}
\end{table}
During the 150 episodes used for the selection, the models use their experts very unevenly. The most used third of the experts of a layer receives 85.8\% of the selections in DeepSeek (Figure~\ref{fig:teaser}b) and between 60.9\% and 79.3\% in the other five models (Table~\ref{tab:usage}). Table~\ref{tab:main} shows the success rates after the less used experts are deleted.

DeepSeek and Nemotron need only a third of their experts and lose 1.6 percentage points each. The other four models need half of their experts, with which Qwen loses 0.8 points, MiniMax 2.4 and Ling 3.8, while GLM gains 1.6. With only a third, Qwen and Ling lose 11.2 and 10.2 points. MiniMax and GLM then succeed in only 0 of 51 and 13 of 141 episodes, against 20 and 45 for their base models, so we stopped these two runs early. The share of selections alone does not predict how many experts a model needs, because the kept experts receive 79\% of the selections both in Qwen with a third and in MiniMax with half, but Qwen loses 11.2 points and MiniMax only 2.4.

The result also holds in new scenes and transfers to another benchmark. On seeds 4--10 alone, DeepSeek goes from 57.1\% to 54.3\%, and the other models, Nemotron with a third of its experts and the rest with half, change by $-3.4$ to $+3.7$ points. LIBERO-Pro has other tasks and another simulator, but the pruned models keep the experts selected on RoboTwin. DeepSeek goes from 60.3\% to 58.5\% there, Ling loses 5.7 points, and the other four models change by $-2.7$ to $+2.0$ points.

With fewer than 128 experts per layer, the success of DeepSeek falls quickly. Over 500 episodes, it is 57.6\% for the base model, 45.2\% with 96 experts and 11.0\% with 64 (Figure~\ref{fig:teaser}b and Table~\ref{tab:keep}).

\subsection{Which episodes to select from}
\label{sec:exp:choice}
\begin{table}[!htbp]
\centering\small
\begin{minipage}[t]{.46\linewidth}
\vspace{0pt}\centering
\begin{tikzpicture}
\begin{axis}[width=\linewidth, height=4.1cm, xmode=log, x dir=reverse, xmin=17, xmax=600, ymin=90, ymax=100.6, xtick={500,250,100,50,25}, xticklabels={500,250,100,50,25}, minor tick style={draw=none}, ytick={90,95,100}, axis lines*=left, ymajorgrids, grid style={black!10}, tick style={draw=none}, axis line style={black!40}, tick label style={font=\footnotesize}, label style={font=\footnotesize}, xlabel={Episodes used to select}, ylabel={Same experts (\%)}, clip=false, legend style={at={(.03,.02)}, anchor=south west, draw=none, fill=none, font=\scriptsize, legend cell align=left, row sep=-2pt}]
\addplot[nvidiagreen!85!black, line width=1.5pt, mark=*, mark size=1.8pt] coordinates {(500,100.0) (250,99.5) (150,99.3) (100,99.0) (50,98.6) (25,97.9)}; \addlegendentry{Within RoboTwin}
\addplot[black!40, line width=1.3pt, mark=square*, mark size=1.6pt] coordinates {(240,100.0) (160,99.6) (80,99.3) (40,98.8)}; \addlegendentry{Within LIBERO-Pro}
\addplot[black!80, dashed, line width=1.1pt, mark=*, mark size=1.5pt, mark options={solid}] coordinates {(500,96.6) (250,96.6) (150,96.5) (100,96.4) (50,96.3) (25,96.0)}; \addlegendentry{Across the two simulators}
\node[font=\scriptsize, anchor=west, xshift=3pt, yshift=1pt, text=nvidiagreen!60!black] at (axis cs:25,97.9) {97.9};
\node[font=\scriptsize, anchor=west, xshift=3pt, yshift=-1pt] at (axis cs:25,96.0) {96.0};
\end{axis}
\end{tikzpicture}
\asfigure
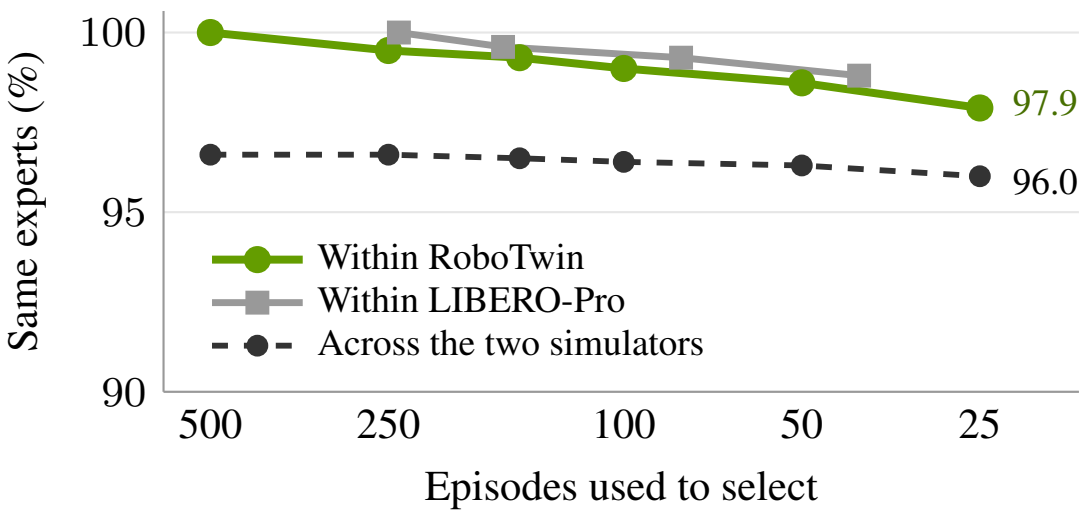
\caption{\textbf{The selection is stable.} Share of the 128 kept experts that stay the same.}
\label{fig:moves}
\end{minipage}\hfill
\begin{minipage}[t]{.51\linewidth}
\vspace{0pt}\centering
\setlength{\tabcolsep}{3pt}
\caption{\textbf{Episodes needed to select the experts.} RoboTwin success rates with 128 experts per layer. Same experts is the share in common with the selection on 150 episodes.}
\label{tab:data}
\begin{tabular}{@{}lrrr@{}}
\toprule
Selection data & Episodes & Same experts (\%) & Success (\%) \\
\midrule
None (base model) & -- & -- & 57.6 \\
50 tasks, 3 seeds & 150 & -- & 56.0 \\
50 tasks, 1 seed & 50 & 98.1 & 57.2 \\
25 tasks, 1 seed & 25 & 97.6 & 55.0 \\
\bottomrule
\end{tabular}
\end{minipage}
\end{table}
We next select the experts from fewer episodes, with 50 episodes (one for each of the 50 tasks) or 25 episodes (one for each of 25 tasks) instead of 150 (three for each of the 50 tasks). Figure~\ref{fig:moves} shows that the selection is stable. We draw random subsets of the episodes, 30 for each size, and compare their selections with the one from all episodes of the same simulator, 500 of RoboTwin or 240 of LIBERO-Pro. With only 25 RoboTwin episodes, 97.9\% of the experts stay the same, averaged over the 40 layers. Across the two simulators, we compare selections from RoboTwin with the one from all 240 LIBERO-Pro episodes, and at least 96.0\% of the experts are the same.

Table~\ref{tab:data} compares the success rates on RoboTwin over 500 episodes. The selection on 150 episodes uses seeds 1--3, and the two smaller ones use seed 6 and share 98.1\% and 97.6\% of their experts with it. Success is 56.0\% with the selection on 150 episodes, 57.2\% with 50 and 55.0\% with 25, against 57.6\% for the base model. A few dozen episodes are therefore enough to select the experts.

\begin{table}[!htbp]
\centering\small
\setlength{\tabcolsep}{8pt}
\caption{\textbf{Selecting the experts on RoboTwin or on LIBERO-Pro.}
Success rates of DeepSeek V4.1 Flash 1214. The experts are selected on episodes of the base model, either 150 of RoboTwin (seeds 1--3) or 240 of LIBERO-Pro (80 tasks with 3 episodes each). The tests cover 500 episodes of RoboTwin and 400 of LIBERO-Pro, and include the tasks and seeds used for the selection.}
\label{tab:source}
\begin{tabular}{@{}lrrr@{}}
\toprule
Selected on & Experts per layer & RoboTwin (\%) & LIBERO-Pro (\%) \\
\midrule
None (base model) & 384 & 57.6 & 60.3 \\
RoboTwin & 128 & 56.0 & 58.5 \\
LIBERO-Pro & 128 & 55.4 & 59.0 \\
\bottomrule
\end{tabular}
\end{table}
The selection also transfers between simulators, since 96.5\% of the experts selected on RoboTwin are also selected on LIBERO-Pro. Those selected on LIBERO-Pro reach 55.4\% on RoboTwin and 59.0\% on LIBERO-Pro. This is close to the 56.0\% and 58.5\% of those selected on RoboTwin, and to the 57.6\% and 60.3\% of the base model (Table~\ref{tab:source}).

\subsection{Speed on a single GPU}
\label{sec:exp:speed}
\begin{table}[!htbp]
\centering\footnotesize
\setlength{\tabcolsep}{8pt}
\caption{\textbf{Inference speed on a single GPU.}
Base is DeepSeek with 384 experts per layer, and Pruned keeps 128 of them. Token/s is measured on one replay of the same 64 requests from 3 episodes, with 30,531 output tokens. Episode is the average time of five runs of a single RoboTwin task, \texttt{place\_empty\_cup}, and Speedup compares it with the first row.}
\label{tab:fast}
\begin{tabular}{@{}lllrrrrr@{}}
\toprule
 &  &  & Experts on GPU & \multicolumn{2}{c}{token/s} &  &  \\
\cmidrule(lr){5-6}
Model & GPU & Placement & (per layer) & Decode & Prefill & Episode (s) & Speedup \\
\midrule
Base & PRO 6000 & Layer offload & all, in 24 of 40 layers & 24.2 & 102 & 662 & 1.0$\times$ \\
Base & PRO 6000 & Popular experts & 247 of 384 & 60.5 & 237 & 326 & 2.0$\times$ \\
Pruned & PRO 6000 & All on GPU & 128 of 128 & 86.9 & 621 & 181 & 3.7$\times$ \\
\midrule
Pruned & RTX 5090 & Expert cache & 58 of 128 & 59.9 & 445 & 274 & 2.4$\times$ \\
\bottomrule
\end{tabular}
\end{table}
The base DeepSeek does not fit into the memory of one workstation GPU, so some of its experts stay in RAM, where the CPU runs them. We run it on an RTX PRO 6000 with 8 CPU cores and at most 180\,GiB of RAM (Table~\ref{tab:fast}). Layer offload, the default, keeps whole layers in RAM and writes 24 tokens per second. Popular experts, our baseline, keeps the most used experts of every layer on the GPU, as in Fiddler~\cite{kamahori2024fiddler}, and reaches 60. The pruned model fits on the GPU completely and reaches 87. On a single task that we run five times, an episode takes 181 seconds on average with the pruned model, against 326 with the baseline and 662 with the default. For the same model, the placement changes only where the experts are stored and computed, not which experts are kept, so we compare only speed.

On a 32\,GB RTX 5090, about 60 of the 128 experts per layer fit. Expert cache starts with the most used experts on the GPU and copies any other expert from RAM when it is selected, where it replaces one that has been used little recently. With this placement and a prefill batch of 512 instead of 64 tokens, the pruned model reaches 60 tokens per second, as many as the baseline on the PRO 6000, and an episode takes 274 seconds.

\subsection{Real robot}
\label{sec:exp:real}
\begin{table}[!htbp]
\centering\small
\caption{\textbf{Successful episodes on a real robot.} DeepSeek V4.1 Flash 1214 on a UR7e arm, before and after pruning.}
\label{tab:real}
\begin{tabular}{@{}lrr@{}}
\toprule
Task & Base, 384 experts & Pruned, 128 experts \\
\midrule
Stack the red block on the green block & 9/10 & 8/10 \\
Put the bread on the plate & 10/10 & 10/10 \\
Put the red ring on a peg & 1/10 & 2/10 \\
\midrule
All & 20/30 & 20/30 \\
\bottomrule
\end{tabular}
\end{table}
Finally, we run DeepSeek on a real UR7e arm, before and after pruning, with ten episodes for each of three tasks. The pruned model keeps the experts selected on RoboTwin, without a new selection for the real robot. Both versions succeed in 20 of 30 episodes, and most of their failures come from putting the ring on a peg (Table~\ref{tab:real}).

The two versions differ in how often they overthink, as the base model writes more than 100,000 tokens in 69 of 500 RoboTwin episodes and the pruned model in only 33. On the real robot, the base model once held the ring above the peg and then began to doubt the position of the peg, since its two cameras disagreed by up to about 1\,cm. It kept measuring for 13 minutes, until we stopped the episode. We do not know why the pruned model overthinks less. Some of the deleted experts may contribute to caution, in which case a pruned model could also be less safe.

\FloatBarrier
\section{Related Work}
\label{sec:related}
\paragraph{Robot-use agents.}
Vision-language-action models are trained on robot demonstrations and predict actions directly~\cite{kim2024openvla}. Another line of work keeps a general model and lets it write programs. Code as Policies~\cite{liang2022cap} showed that language models can write robot code from a few examples. Recent harnesses extend this idea to long episodes, where HexaShell~\cite{gao2026hexashell} shares one robot interface and agent loop across benchmarks and real robots, Auriga~\cite{wang2026auriga} combines tool calls and Python programs under explicit checks, and The Harness~\cite{xu2026harness} mixes code, learned policies and language models. PyRUA-Coder~\cite{si2026pyrua} trains a 27B model for this role. These works improve the agent or its interface. We keep both fixed and ask how much of the model is needed.

\paragraph{Pruning experts.}
Expert pruning removes whole experts to save memory. Criteria include how often an expert is selected~\cite{muzio2024seer}, its gate values together with the size of its output~\cite{lasby2025reap,dong2025easyep}, its frequency together with the variance of its output~\cite{zhang2025mone}, paths of experts across layers~\cite{yang2025pathfinder}, and how well the remaining experts can replace it~\cite{song2026razor}. MoE-Pruner~\cite{xie2024moepruner} removes single weights with the help of the router instead.
Liu et al.~\cite{liu2026score} put many of these criteria into one formulation and find that selection frequency is useful when the target is one specific task, which is our setting.
Closest to our work is EASY-EP~\cite{dong2025easyep}. It shows for DeepSeek-R1 and DeepSeek-V3 that a few examples of a domain, such as mathematics, coding or medicine, activate a small and stable set of experts. We ask the same question for robots, where the model acts in a closed loop, and across six models.

\paragraph{Running large MoE models on small GPUs.}
Offloading keeps all experts and moves some of them to RAM. Fiddler~\cite{kamahori2024fiddler} places popular experts on the GPU and runs the others where it is faster, HybriMoE~\cite{zhong2025hybrimoe} schedules and caches experts between CPU and GPU, and DALI~\cite{zhu2026dali} adapts the assignment to the current workload. Pruning and offloading can be combined, as we do on the RTX 5090, where we offload part of the experts that remain after pruning.

\section{Conclusion and Limitations}
\label{sec:conclusion}
Our results show that a robot does not need every expert of a large model. In all six open MoE models, half or more of the experts can be deleted without retraining, with a loss of at most 3.8 percentage points on RoboTwin. DeepSeek and Nemotron need only a third of their experts and lose 1.6 points. For DeepSeek, a few dozen robot episodes are enough to select the experts, and the pruned model also works in new scenes, in another simulator and on a real robot. Since it fits on one workstation GPU, its speed rises from 60 to 87 tokens per second, and it still reaches 60 on a 32\,GB RTX 5090. We therefore argue that large models are needed for training, not for deployment, where a robot can run on only the part that its task needs.

\paragraph{Limitations.}
The RoboTwin tests use the same 50 tasks as the selection, in new scenes but not with new tasks. The real-robot test covers one model and three tasks, with ten episodes each. We did not measure what the pruned models lose outside robot tasks, or whether they are less safe, as the deleted experts may focus on such tasks.

{\small
\bibliographystyle{unsrtnat}
\bibliography{main}
}
\clearpage
\appendix
\makeatletter\setlength{\@fptop}{0pt}\makeatother
\begin{center}
{\LARGE\bfseries Appendix}
\end{center}
\section{Experimental settings}
\label{sec:app:setup}
Table~\ref{tab:versions} lists the checkpoint and the precision of each model, and Table~\ref{tab:setup} the settings that all models share. Each pruned model is made from the same files as its base model by deleting experts, with all other settings unchanged. All models use their lowest reasoning level, which is medium for Nemotron, while Ling can only switch reasoning on or off and uses on. Table~\ref{tab:cards} compares the architectures, in which a layer has between 128 and 512 experts and a token uses between 4 and 22 of them. The experts are ranked as described in Section~\ref{sec:method:rank}, except in the last layer of Qwen and MiniMax, which sees almost no prefill tokens, so that only thinking and answer count there, with one half each.

\begin{table}[!htbp]
\centering\footnotesize
\setlength{\tabcolsep}{3pt}
\caption{\textbf{Model versions.}
Commit is the revision on Hugging Face, Ctx.\ the token limit per episode (458,752 or 196,608), and Effort the reasoning level.}
\label{tab:versions}
\sbox{\tabbox}{\begin{tabular}{@{}llllrl@{}}
\toprule
Model & Checkpoint (Hugging Face) & Commit & Precision & Ctx. & Effort \\
\midrule
DeepSeek V4.1 Flash 1214 & {\scriptsize\texttt{unsloth/DeepSeek-V4.1-Flash-1214-GGUF}} & {\scriptsize\texttt{d84dcde}} & 1-bit UD-IQ1\_M & 459k & low \\
Nemotron 3.5 Super VL & {\scriptsize\texttt{unsloth/NVIDIA-Nemotron-3.5-Super-VL-120B-A12B-GGUF}} & {\scriptsize\texttt{75a5829}} & 4-bit NVFP4 & 197k & medium \\
Qwen3.8-Flash-Next & {\scriptsize\texttt{unsloth/Qwen3.8-Flash-Next-GGUF}} & {\scriptsize\texttt{f5d175d}} & 8-bit Q8\_0 & 197k & low \\
MiniMax M3.1 Flash & {\scriptsize\texttt{MiniMaxAI/MiniMax-M3.1-Flash}} & {\scriptsize\texttt{ce7f4df}} & 4-bit NVFP4 & 197k & low \\
GLM-5.3-Flash & {\scriptsize\texttt{unsloth/GLM-5.3-Flash-GGUF}} & {\scriptsize\texttt{a38483c}} & 8-bit Q8\_0 & 197k & low \\
Ling 3.3 Flash & {\scriptsize\texttt{inclusionAI/Ling-3.3-flash}} & {\scriptsize\texttt{074dfae}} & 8-bit FP8 & 197k & on \\
\bottomrule
\end{tabular}}\ifdim\wd\tabbox>\linewidth\resizebox{\linewidth}{!}{\usebox{\tabbox}}\else\usebox{\tabbox}\fi
\end{table}
\begin{table}[!htbp]
\centering\small
\caption{\textbf{Settings shared by all models.}}
\label{tab:setup}
\begin{tabular}{@{}lp{0.8\textwidth}@{}}
\toprule
Item & Setting \\
\midrule
Simulator & RoboTwin (commit cf4872c), \texttt{demo\_randomized} \\
Sampling & temperature 0.6, top-$p$ 0.95, top-$k$ 20, seed 1 \\
Budget per episode & 100 requests, 16{,}384 tokens per reply (4{,}096 with 96, 64 and 32 experts), 200 Python calls, 240 motion calls, 5\,h \\
Valid seeds & the scripted solution of RoboTwin succeeds, and a restart reproduces the first frame and the instruction; each task takes its lowest unused valid seed \\
\bottomrule
\end{tabular}
\end{table}
\begin{table}[!htbp]
\centering\small
\setlength{\tabcolsep}{5pt}
\caption{\textbf{Architecture of the tested models.} Active is the number of experts that a token uses in one layer, which pruning does not change. One expert is the number of parameters of one expert, and Context layers are the layers that pass information between tokens.}
\label{tab:cards}
\begin{tabular}{@{}lrrrrrl@{}}
\toprule
Model & Parameters & MoE layers & Experts per layer & Active & One expert & Context layers \\
\midrule
DeepSeek V4.1 Flash 1214 & 763 B & 40 & 384 & 6 & 35.4 M & 40 sparse-attention layers \\
Nemotron 3.5 Super VL & 120 B & 40 & 512 & 22 & 5.5 M & 40 Mamba + 8 attention layers \\
Qwen3.8-Flash-Next & 180 B & 48 & 512 & 10 & 4.9 M & 36 linear + 12 sparse-attention layers \\
MiniMax M3.1 Flash & 428 B & 57 & 128 & 4 & 56.6 M & 60 sparse-attention layers \\
GLM-5.3-Flash & 321 B & 42 & 288 & 8 & 25.2 M & 34 linear + 11 sparse-attention layers \\
Ling 3.3 Flash & 564 B & 68 & 512 & 8 & 15.7 M & 72 layers \\
\bottomrule
\end{tabular}

\end{table}

\section{Results by number of experts}
\label{sec:app:fewer}
Table~\ref{tab:keep} gives the success of DeepSeek on RoboTwin for every number of experts that we tested. It stays close to that of the base model with 192 or 128 experts per layer and falls quickly below 128. With 32 experts, we ran only seeds 1--5 (250 episodes). With 96, 64 and 32 experts, a reply is limited to 4,096 tokens instead of 16,384. Table~\ref{tab:usage} adds the share of selections that the kept experts receive, for all six models. In the five models tested with half of their experts, this half receives between 77.8\% and 93.8\% of the selections.

\begin{table}[!htbp]
\centering\small
\setlength{\tabcolsep}{4pt}
\caption{\textbf{Experts kept per layer in DeepSeek V4.1 Flash 1214.}
Every size is selected from the same 150 episodes and tested on the same 500 RoboTwin episodes, except 32 experts, which were tested on 250. Expert size is the total weight of the experts.}
\label{tab:keep}
\sbox{\tabbox}{\begin{tabular}{@{}rrr@{}}
\toprule
Experts & Expert & Success \\
per layer & size (GB) & (\%) \\
\midrule
384 & 132.2 & 57.6 \\
192 & 66.1 & 58.4 \\
128 & 44.1 & 56.0 \\
96 & 33.0 & 45.2 \\
64 & 22.0 & 11.0 \\
32 & 11.0 & 0.0 \\
\bottomrule
\end{tabular}}\ifdim\wd\tabbox>\linewidth\resizebox{\linewidth}{!}{\usebox{\tabbox}}\else\usebox{\tabbox}\fi
\end{table}

\begin{table}[!htbp]
\centering\small
\setlength{\tabcolsep}{5pt}
\caption{\textbf{Share of the selections that the kept experts receive, and success on RoboTwin.}
The share is measured in the base model over the 150 episodes used for the selection, with the three phases and the 50 tasks weighted equally. Scenes is the number of scenes that both versions have played, on which the success rates are computed. $\Delta$ is Pruned minus Base in percentage points.}
\label{tab:usage}
\sbox{\tabbox}{\begin{tabular}{@{}lrrrrrrr@{}}
\toprule
 & Experts & Kept & Share of & \multicolumn{3}{c}{RoboTwin (\%)} &  \\
\cmidrule(lr){5-7}
Model & per layer & (\%) & selections (\%) & Base & Pruned & $\Delta$ & Scenes \\
\midrule
DeepSeek V4.1 Flash 1214 & 192\,/\,384 & 50 & 93.8 & 57.6 & 58.4 & $+0.8$ & 500 \\
 & 128\,/\,384 & 33 & 85.8 & 57.6 & 56.0 & $-1.6$ & 500 \\
 & 96\,/\,384 & 25 & 79.3 & 57.6 & 45.2 & $-12.4$ & 500 \\
 & 64\,/\,384 & 17 & 69.6 & 57.6 & 11.0 & $-46.6$ & 500 \\
 & 32\,/\,384 & 8 & 53.2 & 56.8 & 0.0 & $-56.8$ & 250 \\
\addlinespace[2pt]
Nemotron 3.5 Super VL & 171\,/\,512 & 33 & 60.9 & 19.8 & 18.2 & $-1.6$ & 500 \\
\addlinespace[2pt]
Qwen3.8-Flash-Next & 256\,/\,512 & 50 & 90.7 & 41.2 & 40.4 & $-0.8$ & 500 \\
 & 171\,/\,512 & 33 & 79.1 & 41.2 & 30.0 & $-11.2$ & 500 \\
\addlinespace[2pt]
MiniMax M3.1 Flash & 64\,/\,128 & 50 & 79.1 & 36.0 & 33.6 & $-2.4$ & 500 \\
 & 43\,/\,128 & 34 & 64.5 & 39.2 & 0.0 & $-39.2$ & 51 \\
\addlinespace[2pt]
GLM-5.3-Flash & 144\,/\,288 & 50 & 77.8 & 29.4 & 31.0 & $+1.6$ & 500 \\
 & 96\,/\,288 & 33 & 63.2 & 31.9 & 9.2 & $-22.7$ & 141 \\
\addlinespace[2pt]
Ling 3.3 Flash & 256\,/\,512 & 50 & 90.3 & 54.2 & 50.4 & $-3.8$ & 500 \\
 & 168\,/\,512 & 33 & 79.3 & 54.2 & 44.0 & $-10.2$ & 500 \\
\bottomrule
\end{tabular}}\ifdim\wd\tabbox>\linewidth\resizebox{\linewidth}{!}{\usebox{\tabbox}}\else\usebox{\tabbox}\fi
\end{table}

\section{Results by seed and by suite}
\label{sec:app:seeds}
Table~\ref{tab:seeds} lists the RoboTwin results of DeepSeek by seed. Over seeds 1--10, success ranges from 46\% to 62\% for the base model and from 46\% to 64\% for the pruned one. Table~\ref{tab:libero} splits the LIBERO-Pro results of DeepSeek by suite, and Table~\ref{tab:changes} those of all models by the kind of change. With changed positions, DeepSeek goes from 66.5\% to 62.5\%, and with changed goals from 54.0\% to 54.5\%. One episode of the base model (Task, Long) was stopped after 148 minutes to free its GPUs, when its progress had already been seen, and succeeded when it was run again from the start. Counted as a failure, the base model would have 240 successes (60.0\%). For reference, we also run DeepSeek through its official API, which serves the original weights of the same release. Our local models are quantized to 1 bit, so the API differs from the pruned model in both quantization and pruning.

\begin{table}[!htbp]
\centering\small
\setlength{\tabcolsep}{6pt}
\caption{\textbf{RoboTwin results by seed.}
Each seed is one episode of each of the 50 tasks. The numbers above the columns are the experts kept per layer. Succ.\ is the number of successful episodes.}
\label{tab:seeds}
\sbox{\tabbox}{\begin{tabular}{@{}l*{5}{rr}@{}}
\toprule
& \multicolumn{2}{c}{Official API} & \multicolumn{2}{c}{384 (base)} & \multicolumn{2}{c}{128 (pruned)} & \multicolumn{2}{c}{96} & \multicolumn{2}{c}{64} \\
\cmidrule(lr){2-3}\cmidrule(lr){4-5}\cmidrule(lr){6-7}\cmidrule(lr){8-9}\cmidrule(lr){10-11} Seed & Succ. & \% & Succ. & \% & Succ. & \% & Succ. & \% & Succ. & \% \\
\midrule
\multicolumn{11}{@{}l}{\emph{Used to select the experts}} \\
1 & 24 & 48.0 & 31 & 62.0 & 32 & 64.0 & 27 & 54.0 & 5 & 10.0 \\
2 & 23 & 46.0 & 26 & 52.0 & 31 & 62.0 & 18 & 36.0 & 3 & 6.0 \\
3 & 30 & 60.0 & 31 & 62.0 & 27 & 54.0 & 27 & 54.0 & 6 & 12.0 \\
\midrule
\multicolumn{11}{@{}l}{\emph{Held out}} \\
4 & 33 & 66.0 & 31 & 62.0 & 32 & 64.0 & 25 & 50.0 & 6 & 12.0 \\
5 & 26 & 52.0 & 23 & 46.0 & 30 & 60.0 & 20 & 40.0 & 7 & 14.0 \\
6 & 24 & 48.0 & 29 & 58.0 & 23 & 46.0 & 25 & 50.0 & 4 & 8.0 \\
7 & 29 & 58.0 & 31 & 62.0 & 26 & 52.0 & 19 & 38.0 & 10 & 20.0 \\
8 & 22 & 44.0 & 27 & 54.0 & 27 & 54.0 & 23 & 46.0 & 4 & 8.0 \\
9 & 29 & 58.0 & 31 & 62.0 & 28 & 56.0 & 21 & 42.0 & 6 & 12.0 \\
10 & 26 & 52.0 & 28 & 56.0 & 24 & 48.0 & 21 & 42.0 & 4 & 8.0 \\
\midrule
1--5 & 136 & 54.4 & 142 & 56.8 & 152 & 60.8 & 117 & 46.8 & 27 & 10.8 \\
1--10 & 266 & 53.2 & 288 & 57.6 & 280 & 56.0 & 226 & 45.2 & 55 & 11.0 \\
\bottomrule
\end{tabular}}\ifdim\wd\tabbox>\linewidth\resizebox{\linewidth}{!}{\usebox{\tabbox}}\else\usebox{\tabbox}\fi
\end{table}
\begin{table}[!htbp]
\centering\small
\setlength{\tabcolsep}{7pt}
\caption{\textbf{LIBERO-Pro results by suite.}
Position (changed positions) and Task (changed goals) are the two kinds of change, with 10 tasks per suite and 5 episodes per task. All columns cover the same tasks and seeds, and LIBERO-Pro was not used to select the experts.}
\label{tab:libero}
\sbox{\tabbox}{\begin{tabular}{@{}l*{3}{rr}@{}}
\toprule
& \multicolumn{2}{c}{Base} & \multicolumn{2}{c}{Pruned} & \multicolumn{2}{c}{Official API} \\
\cmidrule(lr){2-3}\cmidrule(lr){4-5}\cmidrule(l){6-7} Suite & Succ. & \% & Succ. & \% & Succ. & \% \\
\midrule
\multicolumn{7}{@{}l}{\emph{Position}} \\
Spatial & 40 & 80.0 & 33 & 66.0 & 30 & 60.0 \\
Object & 46 & 92.0 & 43 & 86.0 & 39 & 78.0 \\
Goal & 26 & 52.0 & 29 & 58.0 & 27 & 54.0 \\
Long & 21 & 42.0 & 20 & 40.0 & 21 & 42.0 \\
Subtotal & 133 & 66.5 & 125 & 62.5 & 117 & 58.5 \\
\midrule
\multicolumn{7}{@{}l}{\emph{Task}} \\
Spatial & 36 & 72.0 & 39 & 78.0 & 32 & 64.0 \\
Object & 42 & 84.0 & 41 & 82.0 & 38 & 76.0 \\
Goal & 11 & 22.0 & 11 & 22.0 & 11 & 22.0 \\
Long & 19 & 38.0 & 18 & 36.0 & 22 & 44.0 \\
Subtotal & 108 & 54.0 & 109 & 54.5 & 103 & 51.5 \\
\midrule
Both & 241 & 60.3 & 234 & 58.5 & 220 & 55.0 \\
\bottomrule
\end{tabular}}\ifdim\wd\tabbox>\linewidth\resizebox{\linewidth}{!}{\usebox{\tabbox}}\else\usebox{\tabbox}\fi
\end{table}

\begin{table}[!htbp]
\centering\small
\setlength{\tabcolsep}{5pt}
\caption{\textbf{LIBERO-Pro success rates (\%) for position and task changes.} 40 tasks with 5 episodes each, 200 episodes per column. Experts kept is the number per layer after pruning.}
\label{tab:changes}
\begin{tabular}{@{}lrrrrr@{}}
\toprule
 & Experts & \multicolumn{2}{c}{Position} & \multicolumn{2}{c}{Task} \\
\cmidrule(lr){3-4}\cmidrule(l){5-6}
Model & kept & Base & Pruned & Base & Pruned \\
\midrule
DeepSeek V4.1 Flash 1214 & 128 & 66.5 & 62.5 & 54.0 & 54.5 \\
\addlinespace[2pt]
Nemotron 3.5 Super VL & 171 & 6.5 & 5.5 & 11.5 & 7.0 \\
\addlinespace[2pt]
\multirow{2}{*}{Qwen3.8-Flash-Next} & 171 & \multirow{2}{*}{28.0} & 21.5 & \multirow{2}{*}{26.0} & 21.0 \\
 & 256 &  & 29.0 &  & 29.0 \\
\addlinespace[2pt]
MiniMax M3.1 Flash & 64 & 21.5 & 19.0 & 19.0 & 19.0 \\
\addlinespace[2pt]
GLM-5.3-Flash & 144 & 19.0 & 15.5 & 16.0 & 18.0 \\
\addlinespace[2pt]
\multirow{2}{*}{Ling 3.3 Flash} & 168 & \multirow{2}{*}{41.0} & 34.0 & \multirow{2}{*}{42.0} & 33.5 \\
 & 256 &  & 38.5 &  & 33.0 \\
\bottomrule
\end{tabular}

\end{table}

\section{Results by task}
\label{sec:app:tasks}
Table~\ref{tab:tasks} lists the results of DeepSeek for each of the 50 tasks, with the official API for comparison. In 46 tasks, the base and the pruned model differ by at most two of ten episodes. Both succeed in every episode of seven tasks, such as \texttt{click\_bell}, and fail in every episode of four, such as \texttt{adjust\_bottle}.

\begin{table}[!htbp]
\centering\small
\caption{\textbf{RoboTwin results by task, successes\,/\,episodes.} Seeds 1--10, 10 episodes per task. API is the official API, Base has 384 experts per layer, and Pruned has 128.}
\label{tab:tasks}
\sbox{\tabbox}{\begin{tabular}{@{}lrrr@{\hspace{2em}}lrrr@{}}
\toprule
Task & API & Base & Pruned & Task & API & Base & Pruned \\
\midrule
adjust\_bottle & 0/10 & 0/10 & 0/10 & place\_can\_basket & 7/10 & 8/10 & 6/10 \\
beat\_block\_hammer & 4/10 & 0/10 & 4/10 & place\_cans\_plasticbox & 3/10 & 6/10 & 8/10 \\
blocks\_ranking\_rgb & 5/10 & 5/10 & 6/10 & place\_container\_plate & 9/10 & 9/10 & 8/10 \\
blocks\_ranking\_size & 5/10 & 7/10 & 3/10 & place\_dual\_shoes & 2/10 & 2/10 & 4/10 \\
click\_alarmclock & 6/10 & 6/10 & 5/10 & place\_empty\_cup & 10/10 & 10/10 & 10/10 \\
click\_bell & 10/10 & 10/10 & 10/10 & place\_fan & 3/10 & 4/10 & 2/10 \\
dump\_bin\_bigbin & 0/10 & 0/10 & 1/10 & place\_mouse\_pad & 1/10 & 6/10 & 5/10 \\
grab\_roller & 2/10 & 4/10 & 2/10 & place\_object\_basket & 2/10 & 1/10 & 2/10 \\
handover\_block & 0/10 & 1/10 & 0/10 & place\_object\_scale & 10/10 & 10/10 & 10/10 \\
handover\_mic & 2/10 & 0/10 & 2/10 & place\_object\_stand & 8/10 & 8/10 & 10/10 \\
hanging\_mug & 1/10 & 3/10 & 4/10 & place\_phone\_stand & 7/10 & 9/10 & 5/10 \\
lift\_pot & 9/10 & 7/10 & 6/10 & place\_shoe & 8/10 & 6/10 & 5/10 \\
move\_can\_pot & 7/10 & 8/10 & 9/10 & press\_stapler & 9/10 & 9/10 & 9/10 \\
move\_pillbottle\_pad & 10/10 & 9/10 & 8/10 & put\_bottles\_dustbin & 3/10 & 1/10 & 1/10 \\
move\_playingcard\_away & 1/10 & 2/10 & 1/10 & put\_object\_cabinet & 3/10 & 6/10 & 7/10 \\
move\_stapler\_pad & 3/10 & 4/10 & 5/10 & rotate\_qrcode & 0/10 & 0/10 & 0/10 \\
open\_laptop & 8/10 & 8/10 & 9/10 & scan\_object & 0/10 & 0/10 & 1/10 \\
open\_microwave & 9/10 & 10/10 & 10/10 & shake\_bottle & 10/10 & 9/10 & 9/10 \\
pick\_diverse\_bottles & 0/10 & 0/10 & 0/10 & shake\_bottle\_horizontally & 9/10 & 10/10 & 9/10 \\
pick\_dual\_bottles & 0/10 & 0/10 & 0/10 & stack\_blocks\_three & 10/10 & 9/10 & 9/10 \\
place\_a2b\_left & 7/10 & 10/10 & 10/10 & stack\_blocks\_two & 10/10 & 10/10 & 10/10 \\
place\_a2b\_right & 9/10 & 10/10 & 10/10 & stack\_bowls\_three & 5/10 & 3/10 & 5/10 \\
place\_bread\_basket & 8/10 & 8/10 & 8/10 & stack\_bowls\_two & 7/10 & 10/10 & 7/10 \\
place\_bread\_skillet & 1/10 & 4/10 & 2/10 & stamp\_seal & 8/10 & 8/10 & 6/10 \\
place\_burger\_fries & 6/10 & 9/10 & 9/10 & turn\_switch & 9/10 & 9/10 & 8/10 \\
\bottomrule
\end{tabular}}\ifdim\wd\tabbox>\linewidth\resizebox{\linewidth}{!}{\usebox{\tabbox}}\else\usebox{\tabbox}\fi
\end{table}

\end{document}